\documentclass{article}

\PassOptionsToPackage{numbers, compress}{natbib}

\usepackage[main,final]{neurips_2026}

\usepackage[utf8]{inputenc} 
\usepackage[T1]{fontenc}    

\usepackage{url}            
\usepackage{booktabs}       

\usepackage{nicefrac}       
\usepackage{microtype}      

\usepackage{amsfonts}
\usepackage{textcomp}
\usepackage{xcolor}

\usepackage{amsmath}
\usepackage{graphicx}
\usepackage{amssymb}
\usepackage{amsthm}
\usepackage{subcaption}
\usepackage{mathtools}
\usepackage{algorithmic}
\usepackage{algorithm}
\usepackage{courier} 
\usepackage{wrapfig}
\graphicspath{{./figures/}}
\usepackage{hyperref}

\newcommand{\norm}[1]{\left\Vert #1 \right\Vert}
\numberwithin{equation}{section}
\newcommand{\ee}{{\rm e}\hspace{1pt}}

\newcommand{\dd}{\hspace{1pt}{\rm d}\hspace{0.5pt}}
\newcommand{\abs}[1]{\left| #1 \right|}
\newcommand{\veps}{\varepsilon}

\newcommand{\wh}{\widehat}
\newtheorem{thm}{Theorem}
\newtheorem{lem}[thm]{Lemma}
\newtheorem{cor}[thm]{Corollary}
\newtheorem{prop}[thm]{Proposition}
\newtheorem{defn}[thm]{Definition}
\newtheorem{example}[thm]{\textit{Example}}

\newcommand{\M}{ \mathcal{M} }

\newcommand{\para}[1]{\textbf{#1}}

\title{$f$-Differential Privacy Auditing without \\ Distributional Assumptions}

\author{%
  Antti Koskela \\
  Nokia Bell Labs\\
  Espoo, Finland \\
}

\begin{document}

\maketitle

\begin{abstract}

Empirical auditing of differential privacy guarantees is commonly carried out by reducing a mechanism's output to a one-dimensional score and sweeping a threshold to infer whether a sample was used in training. Such a sweep is able to recover the full trade-off curve only if the score distributions have a monotone likelihood ratio. Notably, this is a property of the chosen score and not of the mechanism, and arbitrary post-processing does not generally preserve this property. Moreover, fitting a parametric trade-off curve to test points can produce invalid privacy lower bounds. Due to these reasons, most of the existing auditing methods may either lead to pessimistic lower bounds or give false lower bounds. We propose an auditing method that assumes neither monotonicity nor smoothness nor a parametric trade-off family, is able to accurately approximate the trade-off function and comes with high-confidence guarantees. On toy problems with non-monotone likelihood ratios and in black-box auditing of DP-SGD, it gives considerably tighter high-confidence bounds than threshold-based audits, whereas baselines without confidence guarantees can overstate the privacy loss.

\end{abstract}

\section{Introduction}

Differential privacy (DP) guarantees are proven for an idealized mechanism, but a deployed implementation can deviate from it through bugs, misconfigured parameters, or numerical issues. An empirical privacy audit tests the implementation itself: it attacks the implementation and converts the attack's success rates into a high-confidence lower bound on its actual privacy loss. A lower bound above the claimed guarantee exposes bugs, misconfigured parameters, or deviations from an agreed protocol~\cite{tramer2022debugging,nasr2023tight,mironov2012}.
Nearly every audit has the same shape. From executions of a mechanism $\M$ on neighboring datasets $D$ and $D'$, i.e., datasets that differ in one data point, the auditor obtains independent samples from two post-processed distributions $P$ and $Q$~\cite{jagielski2020auditing,nasr2021adversary,pillutla2023unleashing,nasr2023tight,annamalai2024nearly}. Commonly, a high-dimensional output is reduced to a scalar score (e.g., a loss, logit, canary-gradient inner product) and a threshold membership test is applied~\cite{yeom2018privacy,carlini2022membership}. Its false-positive and false-negative rates are then converted into $(\veps,\delta)$ lower bounds~\cite{kairouz2015composition,nasr2023tight}. Some recent methods estimate the score densities directly~\cite{koskela2025density,askin2025general} and furthermore the densities' distinguishability.

Recall that $\M$ is $(\veps,\delta)$-DP if $\mathbb P(\M(D)\in E)\leq\ee^\veps\,\mathbb P(\M(D')\in E)+\delta$ for all neighboring $D,D'$ and all measurable $E$. We use the following hypothesis-testing notation (detailed background in Appendix~\ref{sec:background}). A test $\phi$ maps a score $s$ to the probability $\phi(s)\in[0,1]$ of rejecting $H_0: s\sim P$ in favour of $H_1: s\sim Q$. A rejection region $R$ corresponds to the test $\phi=\mathbf 1_R$, and $P(R)$ is the probability that a score drawn from $P$ lands in $R$. For a test $0\leq\phi\leq1$, write $\alpha_\phi=\mathbb E_P\phi$ for its type I error and $\beta_\phi=1-\mathbb E_Q\phi$ for its type II error. The trade-off function of $P$ against $Q$ and the hockey-stick divergence of order $\lambda\geq0$ are given as
\begin{equation} \label{eq:main_objects}
T(P,Q)(\alpha)=\inf\nolimits_{\phi:\,\mathbb E_P\phi\leq\alpha}\beta_\phi,\qquad
H_\lambda(Q\Vert P)=\sup\nolimits_R\{Q(R)-\lambda P(R)\}.
\end{equation}
The two objects are related by convex duality and can be converted to each other. 
For example, for every $\lambda\geq0$,
\begin{equation} \label{eq:T_to_H}
H_\lambda(Q\Vert P)=\sup\nolimits_{\alpha\in[0,1]}\big\{1-\lambda\alpha-T(P,Q)(\alpha)\big\}.
\end{equation}
At the level of mechanisms, for a trade-off function $f$ set
$\delta_f(\veps):=\sup\nolimits_{\alpha\in[0,1]}\{1-\ee^\veps\alpha-f(\alpha)\}.$
A mechanism $\M$ is $f$-DP if and only if it is $(\veps,\delta_f(\veps))$-DP for every $\veps\geq0$. Conversely, a mechanism with privacy profile $\delta_\M(\veps)$ is $f$-DP with $f=\sup_{\veps\geq0}f_{\veps,\delta_\M(\veps)}$, where $f_{\veps,\delta}(\alpha)=\max\{0,\,1-\delta-\ee^\veps\alpha,\,\ee^{-\veps}(1-\delta-\alpha)\}$ (see Proposition~5 of~\cite{dong2022gaussian}).

Denote $\delta_{P,Q}(\veps):=\max\{H_{\ee^\veps}(P\Vert Q),\,H_{\ee^\veps}(Q\Vert P)\}$,
the score privacy profile. By \eqref{eq:T_to_H}, a high-confidence upper bound on $T(P,Q)$ or on $T(Q,P)$ gives a high-confidence lower bound on the corresponding directional divergence, and hence on $\delta_{P,Q}$. Since $P$ and $Q$ are post-processings of $\M(D)$ and $\M(D')$, the data-processing inequality gives $T(P,Q)\geq T\big(\M(D),\M(D')\big)$ and $\delta_{P,Q}(\veps)\leq\delta_\M(\veps)$ for all $\veps$, so any high-confidence violation inferred from the scores holds for the mechanism as well.

The Neyman--Pearson lemma says that an optimal region is a likelihood-ratio level set $R_\eta=\{s:q(s)/p(s)>\eta\}$, where $p$ and $q$ denote the density functions of $P$ and $Q$, respectively. A threshold sweep restricts these regions to half-lines. If $q/p$ is monotone, this restriction loses nothing. Conversely, by Proposition~\ref{prop:threshold_mlr}, a one-sided threshold sweep recovers $T(P,Q)$ only if $q/p$ is almost-everywhere monotone. Notice that monotonicity is a property of the chosen score, not of the underlying mechanism $\M$, and arbitrary score post-processing need not preserve it.


A second difficulty is finite-sample certification of $f$-DP upper bounds. The $f$-DP audit of~\cite{nasr2023tight} fits a parametric trade-off family which may lead to false trade-off function upper bounds. The histogram method of~\cite{koskela2025density} and the density estimator of~\cite{askin2025general} do not give guaranteed trade-off function upper bounds. We propose a method that gives high-confidence $f$-DP upper bounds, where a selection sample may propose arbitrary rejection regions, and an independent evaluation sample gives a high-confidence $f$-DP upper bound.

We illustrate these failure modes on toy problems with non-monotone likelihood ratios, where ours is the only method that both holds with high confidence and is close to the truth, and on the loss scores of black-box audits of DP-SGD~\cite{Abadi2016} (Section~\ref{sec:experiments_main}).

\section{A Toy Problem: Where Existing Audits Fail} \label{sec:toy}

We use a simple closed-form example to illustrate the failure modes of existing auditing methods.
\begin{defn} \label{def:needle}
Let $I \subset (0,1)$ be an interval of width $w = \abs{I}$ and let $\rho \in (0,1)$. Define the score distributions
\begin{equation} \label{eq:needle}
        P = \mathrm{Unif}(0,1), \qquad Q = (1-\rho) \cdot \mathrm{Unif}(0,1) + \rho \cdot \mathrm{Unif}(I).
\end{equation}
We denote the width of the interval $w := \abs{I}$ and for the numerical illustrations we fix
\begin{equation} \label{eq:toy_params}
I = [0.495,\, 0.505], \qquad \rho = 0.3.
\end{equation}
\end{defn}
This can be seen as a mechanism that with probability $1-\rho$ produces a score with no membership information at all, and with probability $\rho$ a score confined to the narrow interval $I$. 
The likelihood ratio takes exactly two values,
\begin{equation} \label{eq:needle_lr}
\frac{q(t)}{p(t)} = \begin{cases}
(1-\rho) + \rho/w = 30.7, & t \in I, \\
1-\rho = 0.7, & t \notin I,
\end{cases}
\end{equation}
and is therefore non-monotone: it jumps from $1-\rho$ to $(1-\rho)+\rho/w$ at the left endpoint of $I$ and back to $1-\rho$ at the right endpoint. 
The trade-off function and privacy profile are given as follows.
\begin{lem} \label{lem:needle_truth}
Consider Definition~\ref{def:needle} and write $A = P(I) = w$ and $B = Q(I) = (1-\rho) \, w + \rho$. Then $T(P,Q)$ is the piecewise linear function joining $(0,1)$, $(A, 1-B)$, and $(1,0)$,
$$
T(P,Q)(\alpha) = \begin{cases} 1 - \big( (1-\rho) + \rho/w \big) \, \alpha, & \alpha \leq w, \\ (1-\rho) \, (1-\alpha), & \alpha \geq w, \end{cases}
$$
with the single kink at $(A,1-B)$, and the privacy profile of the pair is, for $\veps \geq 0$,
\begin{equation} \label{eq:needle_profile}
\delta(\veps) = \big[ Q(I) - \ee^{\veps} P(I) \big]_+ = \big[ \rho + (1-\rho) \, w - w \, \ee^{\veps} \big]_+ .
\end{equation}
In particular $\delta(\veps) = 0$ for all $\veps \geq \veps_{\max} := \log\big( (1-\rho) + \rho/w \big)$, so the pair is $\veps_{\max}$-DP. With Eq.~\eqref{eq:toy_params}, the kink is at $(0.01,\, 0.693)$, $\delta(\veps) = [0.307 - 0.01 \, \ee^{\veps}]_+$, and $\veps_{\max} = \log 30.7 = 3.4243$.
\end{lem}

\subsection{MI with Thresholds Leads to Pessimistic Lower Bounds}

Most auditing pipelines threshold a scalar score, i.e., use half-line rejection regions, e.g.,~\cite{jagielski2020auditing,nasr2021adversary,nasr2023tight,pillutla2023unleashing,annamalai2024nearly}, as do the membership inference attacks of~\cite{yeom2018privacy,carlini2022membership}. Since the optimal region $I$ is an interior interval, no half-line captures it. A short calculation gives the exact value of the best threshold attack.

\begin{lem} \label{lem:needle_thr}
For the instance~\eqref{eq:toy_params}, the supremum of $\log \max\{Q(R)/P(R), P(R)/Q(R)\}$ over all half-lines $R$ equals $\log \frac{1}{1-\rho} = 0.3567$, attained by any half-line of positive mass disjoint from $I$.
\end{lem}

\begin{wrapfigure}{r}{0.5\textwidth}
\vspace{-0mm}
\centering
\includegraphics[width=0.5\textwidth]{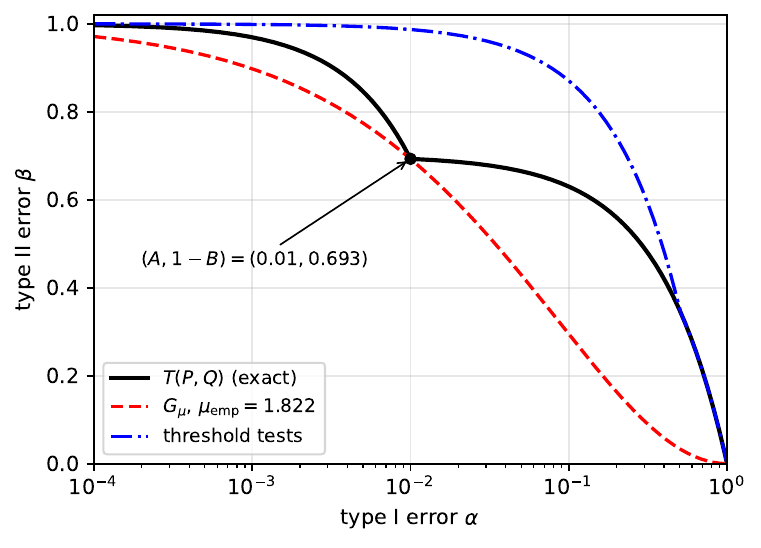}
\caption{Trade-off curves for the toy pair of Def.~\ref{def:needle} with the parameters~\eqref{eq:toy_params}, on a logarithmic $\alpha$-axis. The exact $T(P,Q)$ (Lemma~\ref{lem:needle_truth}) has a single kink at $(A,1-B)=(0.01,\,0.693)$. The curve achievable with threshold tests (Lemma~\ref{lem:needle_thr}) is blind to the spike. The GDP curve $G_{\mu_{\mathrm{emp}}}$, $\mu_{\mathrm{emp}}=1.822$, fitted at the kink lies strictly below $T(P,Q)$ elsewhere: it is a lower bound on $T(P,Q)$, not the upper bound required for converting $\mu_{\mathrm{emp}}$ into $(\veps,\delta)$-lower bounds.}
\label{fig:toy_tradeoff}
\vspace{-11mm}
\end{wrapfigure}

The threshold sweep is entirely blind to the spike on the interval $I$: the reported $\wh \veps_{\mathrm{thr}} = \log \frac{1}{1-\rho} = 0.36$ does not depend on $w$ at all, against a truth of $\veps_{\max} = \log\big((1-\rho)+\rho/w\big) = 3.42$. No choice of threshold can do better (see Figure~\ref{fig:toy_tradeoff}).


\subsection{$f$-Curve Fitting Gives Invalid Bounds}

We next consider the GDP auditing method of~\cite{nasr2023tight} and a case where the auditor has the oracle rejection region $I$, infinitely many samples, and exact error rates. The estimate at the kink $(\bar\alpha, \bar\beta) = (A, 1-B) = \big(w,\, 1 - \rho - (1-\rho) w\big)$ gives (see Appendix~\ref{sec:background} for details)
$$
\mu_{\mathrm{emp}} = \Phi^{-1}(1-\bar\alpha) - \Phi^{-1}(\bar\beta) = 1.8220.
$$
However, this value does not make $G_{\mu_{\mathrm{emp}}}$ an upper bound on the curve given in Lemma~\ref{lem:needle_truth}. Converting it into the Gaussian privacy profile
implicitly requires the opposite inequality $T\leq G_{\mu_{\mathrm{emp}}}$. In this example $T$ instead lies strictly above $G_{\mu_{\mathrm{emp}}}$ except at the kink: $T$ is piecewise linear with a kink at $(A,1-B)$, whereas $G_{\mu}$ 
touches $T$ only at that point. Intuitively, a single operating point $(\bar\alpha,\bar\beta)$ is consistent with many trade-off curves through it. The GDP fit picks the Gaussian one, and when the true curve is less curved, e.g., piecewise linear, the fitted curve lies below it everywhere else and claims more leakage than there is.

Using $\mu_{\mathrm{emp}} = 1.8220$ the privacy profile gives:
\begin{itemize}
\item at $\veps = \veps_{\max} = 3.4243$, where the true $\delta(\veps)$ is $0$, the GDP privacy profile gives $\delta \approx 0.086$,
\item at $\delta = 10^{-3}$, the GDP privacy profile gives $\wh\veps \approx 6.7$ and at $\delta = 10^{-6}$ it gives $\wh\veps \approx 9.8$.
\end{itemize}
An auditor following this conversion (using $\delta=10^{-6}$) would report an empirical $\veps$ nearly three times the true value and could flag a correct implementation as violating its guarantee.

\subsection{KDE Fails on Non-Smooth Densities}

The KDE of~\cite{askin2025general} does not restrict tests to half-lines, but its stated guarantees do not apply to score distributions with discontinuities. Also, an ill-adjusted width parameter of the kernel can smooth away  informative parts of the distributions. Writing $p_b,q_b$ for the Gaussian-convolved densities at bandwidth $b$, their ratio at the center $t = 1/2$ of $I$ is
\begin{equation} \label{eq:kde_attenuation}
\frac{q_b(1/2)}{p_b(1/2)}
=(1-\rho)+\frac{\rho}{w}\,
\frac{2\Phi(w/(2b))-1}{2\Phi(1/(2b))-1}
\;\approx\;(1-\rho)+\frac{\rho}{b\sqrt{2\pi}},
\end{equation}
where the approximation holds for $w\ll b\ll1$. Thus smoothing attenuates the spike part $\rho/w$ of the likelihood ratio by a factor of  $\approx w/b$, and the corresponding $\veps$ by roughly $\log(b/w)$. For the parameters~\eqref{eq:toy_params}, the exact expression in~\eqref{eq:kde_attenuation} gives
$$
\begin{array}{c|ccccc}
b & 0.005 & 0.01 & 0.02 & 0.05 & 0.1 \\ \hline
\log\!\big(\tfrac{q_b(1/2)}{p_b(1/2)}\big) & 3.05 & 2.50 & 1.89 & 1.13 & 0.64
\end{array}
$$
against $\veps_{\max} = 3.4243$. Bandwidth selectors as those used in~\cite{askin2022statistical} target global estimates, 
so a scale $b\gg w$ is realistic unless the narrow feature is somehow known in advance. 
Also, the $(\veps,\delta)$-lower bounds given by the KDE method of~\cite{askin2025general} are not guaranteed high-confidence lower bounds.

\subsection{Bin-Width/Confidence-Width Trade-Offs of Existing Histogram-Based Auditing}

The fixed-bin histogram method of~\cite{koskela2025density} is close to our approach. Resolving a spike of width $w$ requires bins of width $\lesssim w$, hence $k \gtrsim 1/w$ bins. But the confidence correction of that method is  $\tau = \max\{\sqrt{k/n}, \sqrt{2\log(2/\gamma)/n}\}$ multiplied by $(1+\ee^{\veps})$, so the high-confidence profile is
\begin{equation} \label{eq:tv_certified}
\delta_{\mathrm{cert}}(\veps) = \big[ H_{\ee^\veps}(\wh Q \Vert \wh P) - (1+\ee^{\veps}) \sqrt{k/n} \big]_+,
\end{equation}
which degrades as the bins are refined. Two examples, at $n = 10^5$ and $\gamma = 0.05$:
\begin{itemize}
\item \textbf{Coarse bins.} With $k = 15$ equal-width bins, $1/k > w$ and the spike of interval $I$ is averaged into one bin of width $1/k = 0.0667$, whose ratio is $\big( (1-\rho)/k + \rho \big) / (1/k) = 5.20$. The point estimate is $\wh\veps = \log\big( (1-\rho) + \rho k \big) = 1.65$, and~\eqref{eq:tv_certified} is positive only for $\veps \lesssim 1.44$.
\item \textbf{Fine bins.} With $k = 100 = 1/w$, the spike of interval $I$ occupies its own bin and the point estimate is essentially exact, but $\tau = \sqrt{k/n} = 0.0316$ and~\eqref{eq:tv_certified} becomes negative for $\veps \gtrsim 1.89$. Having any $\delta$-lower bound at $\veps = 3$ would require $n \approx 4 \cdot 10^6$.
\end{itemize}
A per-region binomial bound removes the dependence on $k$: for example for test region $R=I$, $n\widehat P(R)\approx n \, w = 1000$ and $n\widehat Q(R)\approx n \, \big( \rho + (1-\rho) w \big) = 30700$, and one-sided Clopper--Pearson bounds give approximately $P(R)\leq0.0107$ and $Q(R)\geq0.3037$. Thus $H_{\ee^\veps}(Q\Vert P)>0$ is guaranteed with $\widehat\veps=\log(0.3037/0.0107)=3.34$ at the same sample size.

\section{Certified Adaptive Auditing} \label{sec:main_method}

Our method splits independent samples from each of $P,Q$ into a selection part $\mathcal D_1$ and an evaluation part $\mathcal D_2$. Using only $\mathcal D_1$, it estimates any post-processing $\widehat\ell$, for example a histogram-based likelihood ratio~\cite{koskela2025density} or a classifier logit~\cite{lopez2017revisiting,bichsel2021dpsniper}, and selects nested regions $\widehat R_k=\{s:\widehat\ell(s)>t_k\}$, $k \in [K]$. 
On $\mathcal D_2$, let $U_{\alpha,k}$ be a one-sided upper confidence bound for $P(\widehat R_k)$ and $L_{q,k}$ a one-sided lower confidence bound for $Q(\widehat R_k)$ for each $k$. We use binomial Clopper--Pearson bounds~\cite{clopper1934use} at level $\gamma/(4K)$ and repeat with $P,Q$ exchanged, so a union bound covers one-sided bounds. By construction, we obtain the following high-probability bound for the trade-off function. 

\begin{thm} \label{thm:main_validity}
With probability at least $1-\gamma$, simultaneously for every selected region,
\begin{equation} \label{eq:main_cert_point}
T(P,Q)(U_{\alpha,k})\leq 1-L_{q,k}.
\end{equation}
On the same event, the greatest convex non-increasing function $\widehat U$ below these points and $(0,1),(1,0)$ satisfies $T(P,Q)\leq\widehat U$ on $[0,1]$. Moreover,
$\widehat\delta(\veps):=\max_k[\,L_{q,k}-\ee^\veps U_{\alpha,k}\,]_+
\leq H_{\ee^\veps}(Q\Vert P)$,
and taking the maximum over both directions gives a valid lower bound on the score privacy profile.
\end{thm}

\para{Intuition.}
By the Neyman--Pearson lemma, the best tests are the level sets of the likelihood ratio $q/p$, which the auditor does not know. The selection sample is used to guess them. A poor guess only gives regions with worse error rates, i.e., a looser bound, never an invalid one, because the error rates of the selected regions are bounded on fresh data. Since every trade-off function is convex, the convex hull of the bounded points is again a valid upper bound. The complete audit is: (i) split the samples; (ii) on $\mathcal D_1$, order candidate regions by an estimate of $q/p$ (we use a histogram with data-dependent bins, Appendix~\ref{sec:selection}); (iii) on $\mathcal D_2$, compute the $4K$ Clopper--Pearson bounds; (iv) convexify. 


\para{Relation to prior auditing methods.}
The certification primitive itself, a region fixed on one sample and its two error rates bounded by binomial intervals on an independent sample, has been considered already in~\cite{cox1975note,wasserman2009high} and is not new to DP auditing either. StatDP~\cite{ding2018detecting} selects candidate events on one set of mechanism runs and tests them on a fresh set. DP-Sniper~\cite{bichsel2021dpsniper} trains a classifier to approximate the posterior, thresholds it at a single fixed level motivated by the Neyman--Pearson lemma, and lower-bounds $\veps$ from Clopper--Pearson bounds computed on held-out runs. The same split-then-test structure underlies also the tests of~\cite{lopez2017revisiting,kim2021classification,lokna2023group}. Closest to ours,~\cite{shi2026testable} give finite-sample confidence bands for the trade-off function, the latter by scanning a fixed class of regions of finite VC dimension, so that the complexity of the class enters the bounds. Here the regions are chosen on a selection sample and only their number enters. Other auditors with statistical guarantees certify a single point of the curve~\cite{askin2025general} or test a claimed curve sequentially~\cite{kutta2026sequential}, rather than giving a high-confidence upper bound on the whole trade-off function. Theorem~\ref{thm:main_validity} gives a nested family of regions in both test directions, turns the high-confidence point-wise bounds into a valid upper bound on the trade-off function by convexification. 

\section{Experimental Results} \label{sec:experiments_main}

\begin{figure}[h!]
\centering
\begin{minipage}[c]{0.42\textwidth}
\centering
\captionof{table}{$\veps$ lower bounds for the toy pair~\eqref{eq:needle} at $n=10^5$, $\delta = 10^{-3}$, $\gamma = 0.05$. Truth: $\veps=3.4210$.}
\label{tab:toy}
\vspace{-1mm}
\footnotesize
\setlength{\tabcolsep}{2pt}
\begin{tabular}{lcc}
\toprule
Method & $\wh \veps$ & High-conf.? \\
\midrule
Threshold sweep  & $0.36$ & yes \\
$\mu$-GDP~\cite{nasr2023tight}, oracle $I$ & $6.71$ & no \\
KDE~\cite{askin2025general}, $b = 0.02$ & $\approx 1.89$ & no \\
Fixed bins~\cite{koskela2025density}, $k=15$ & $1.44$ & yes \\
Fixed bins~\cite{koskela2025density}, $k=100$ & $1.89$ & yes \\
\textbf{This work} & $\mathbf{3.26}$ & \textbf{yes} \\
\bottomrule
\end{tabular}
\end{minipage}\hfill
\begin{minipage}[c]{0.54\textwidth}
\centering
\includegraphics[width=0.92\linewidth]{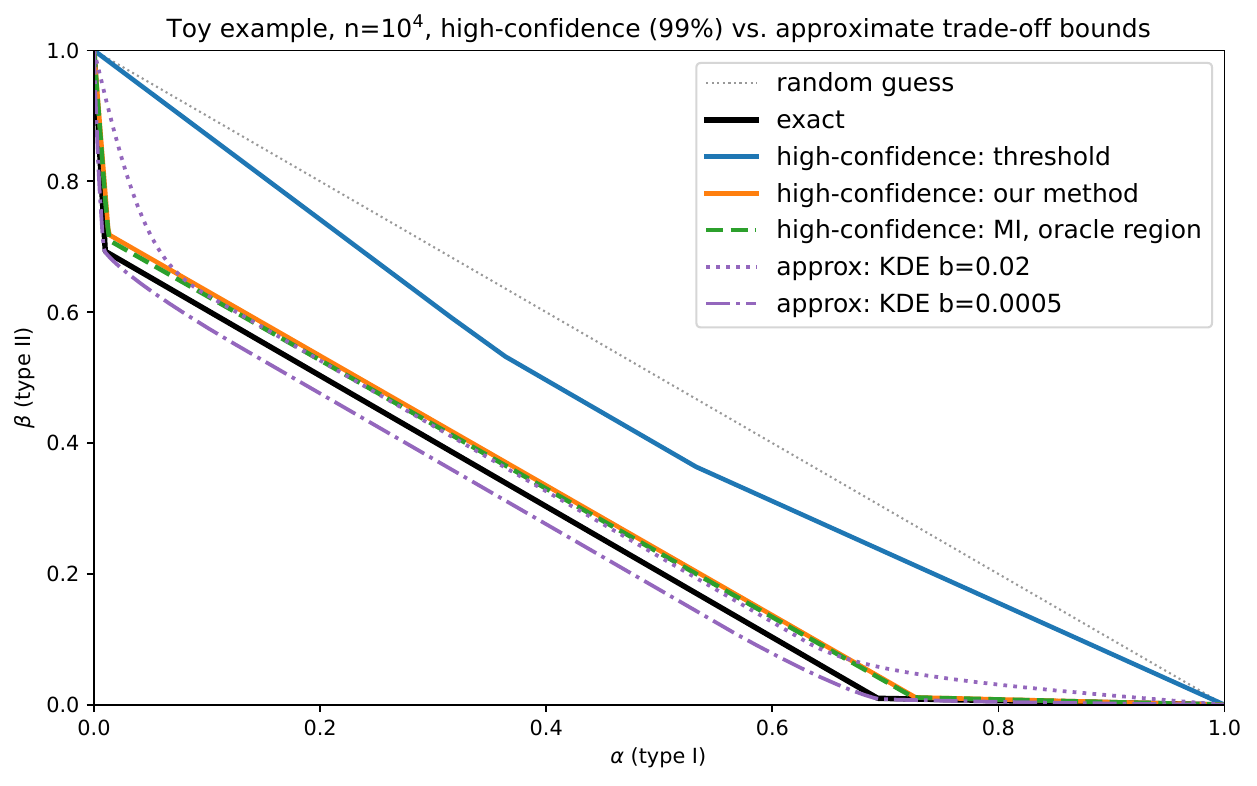}
\vspace{-2mm}
\caption{Toy pair of Def.~\ref{def:needle}: upper bounds on the trade-off function at $n = 10^4$, $\gamma = 0.01$. The small-bandwidth KDE has no confidence guarantee and lies below the exact curve: it is a false upper bound.}
\label{fig:exp_needle_certified}
\end{minipage}
\vspace{-2mm}
\end{figure}

\para{Narrow spike.}
Table~\ref{tab:toy} compares the $\veps$ lower bounds for the toy pair of Definition~\ref{def:needle} at $n = 10^5$; the failures of the baselines are those of Section~\ref{sec:toy} (details in Appendix~\ref{app:toy_details}). Of the three methods with a confidence guarantee, only ours is close to the truth. Figure~\ref{fig:exp_needle_certified} compares the whole curves at $n = 10^4$. The small-bandwidth kernel estimate lies below the exact curve: without a confidence guarantee, it is a false upper bound and overstates $\veps$.

\begin{figure}[h!]
\centering
\includegraphics[width=0.55\linewidth]{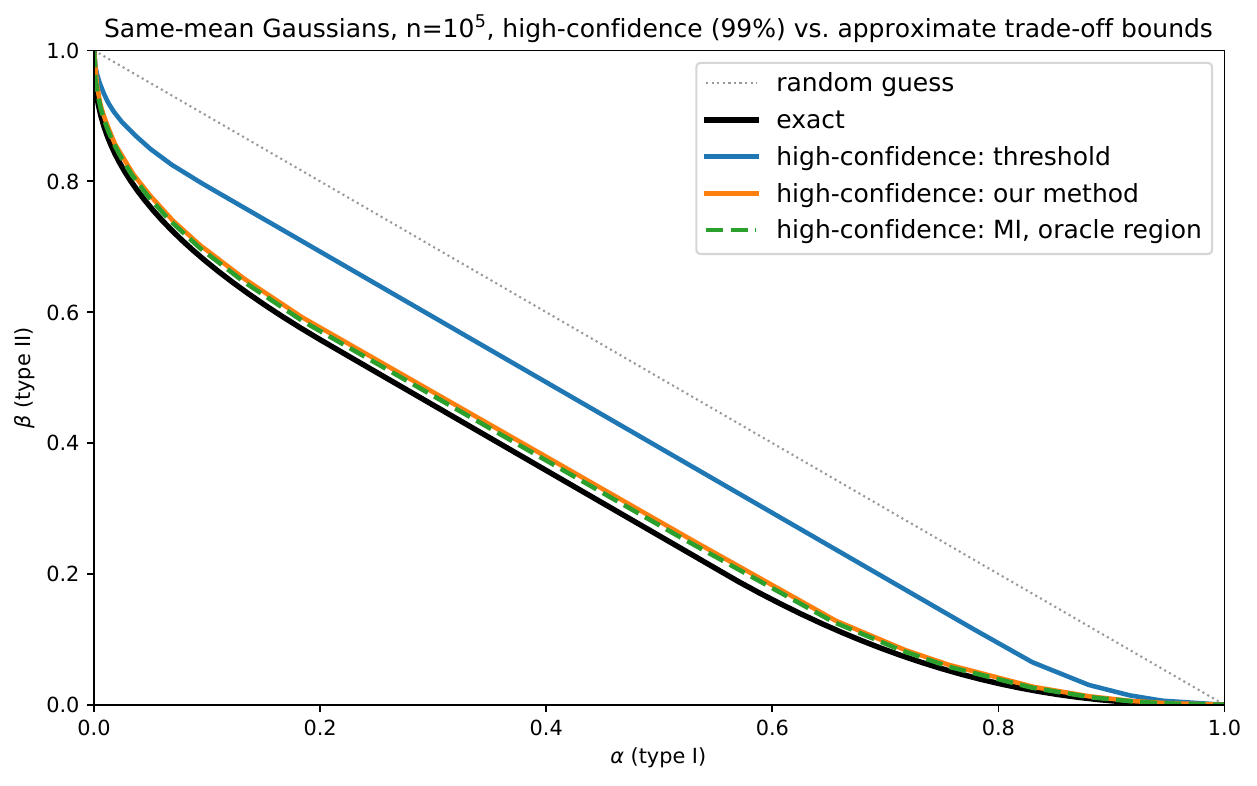}
\caption{Same-mean Gaussian pair~\eqref{eq:vargauss}: high-confidence ($99\%$) upper bounds.} 
\label{fig:exp_vargauss_certified}
\end{figure}

\para{Equal means, different variances.}
The pair
\begin{equation}\label{eq:vargauss}
P = \mathcal{N}(\mu,\sigma_P^2), \qquad Q = \mathcal{N}(\mu,\sigma_Q^2), \qquad \mu = 1,\ \sigma_P = 0.2,\ \sigma_Q = 0.12,
\end{equation}
has a parabolic log-likelihood ratio so the Neyman--Pearson regions are never half-lines, i.e., thresholding is never optimal for auditing. With $n = 10^5$ samples our bound is close to the true trade-off function, whereas the threshold bound remains visibly looser (Figure~\ref{fig:exp_vargauss_certified}). In black-box audits of DP-SGD on MNIST with a random canary label, the loss is bimodal under $P$, with modes on both sides of $Q$, so the likelihood ratio is again not monotone. There too our high-confidence bound is clearly tighter than the threshold bound (Appendix~\ref{sec:experiments_blackbox}).

\bibliographystyle{plain}
\bibliography{random_bib_2}

\newpage

\appendix

\section*{AI Usage Statement}
The author used AI to help implement the experiments, organize the statements and proofs of the theorems, and edit the manuscript. All original ideas, theoretical results and experimental designs are the author’s own. The author checked all AI-assisted content, including code, proofs and reported numbers, and takes full responsibility for the paper.

\section{Related Literature} \label{sec:related}

\para{Score-based auditing of DP-SGD.}
The auditing pipeline we build on, where we reduce the output of a training run to a
scalar score, collect scores under two neighboring datasets, and convert the
success of a membership test into $(\veps,\delta)$ lower bounds, has been considered, e.g.,   in~\cite{jagielski2020auditing,nasr2021adversary} and refined
in~\cite{nasr2023tight}, which introduced the $f$-DP and $\mu$-GDP auditing methods. 
Subsequent work improved these auditing methods~\cite{pillutla2023unleashing,annamalai2024nearly,maddock2023canife},
considered the federated setting~\cite{andrew2024one}, and considered scores used for LLMs~\cite{mitchell2026advancing}. In all of these the test is a threshold
on a scalar score and the confidence statement is a Clopper--Pearson interval
for one operating point. 
One-run auditing~\cite{steinke2023privacy,mahloujifar2024auditing,xiang2025privacy,keinan2025how}
replaces independent training runs by many auditing canaries in a single run and
analyses the resulting guessing game with a different statistical model in
which the per-canary observations are dependent. Our i.i.d.\ score model
corresponds to the multi-run setting and adapting the $f$-DP certification
step to the one-run setting is outside the scope of this paper.

\para{Statistical testing of DP.}
A parallel literature audits arbitrary black-box mechanisms rather than
ML training algorithms. StatDP~\cite{ding2018detecting} selects candidate events on one set
of runs and tests pure $\veps$-DP guarantees on an independent
set. DP-Finder~\cite{bichsel2018dpfinder} optimizes the input pair by gradient
descent on a differentiable surrogate. DP-Sniper~\cite{bichsel2021dpsniper}
replaces tests by a trained classifier, takes the attack region as an upper level set
of the classifier output at a certain level, 
and certifies a lower bound on $\veps$ with Clopper--Pearson bounds on
held-out runs. Delta-Siege~\cite{lokna2023group}
extends the same construction to $(\veps,\delta)$. 

\para{Density estimation for DP auditing.}
The method of work~\cite{koskela2025density} bins the scores and
reports hockey-stick divergences of the binned masses with a multinomial
total-variation correction.~\cite{askin2022statistical} and~\cite{kutta2024lower}
estimate local privacy loss and R\'enyi lower bounds, and the method of~\cite{askin2025general} obtains $f$-DP estimates from kernel density estimates under continuity and uniform-accuracy assumptions.
The work~\cite{lu2024eureka} relates DP estimation to Bayes-optimal
classification under a relaxed privacy notion.

\para{Sample splitting and classifier two-sample tests.}
Fixing a hypothesis on one part of the data and testing it on the rest goes
back at least to~\cite{cox1975note} and it is also behind
the variable selection of~\cite{wasserman2009high} and behind
classifier two-sample tests~\cite{lopez2017revisiting,kim2021classification}. 

\para{Trade-off functions and mechanism comparison.}
The hypothesis-testing view of DP is due to~\cite{wasserman2010statistical}
and was developed into $f$-DP and GDP by~\cite{dong2022gaussian}.
The work~\cite{kaissisbeyond} shows that mechanisms agreeing at one
$(\veps,\delta)$ point can have very different trade-off curves.
Recently, \cite{shi2026testable} study finite-sample tests of whether $T(P,Q)$ lies above a benchmark curve and obtain simultaneous confidence bands by scanning a fixed class of candidate regions of finite VC dimension. Their power guarantees require that the Neyman--Pearson regions belong to that class or, in an extension, be approximable by it. We instead let a selection sample choose regions of arbitrary complexity, so that only the number of selected regions enters the confidence bounds.
Besides its estimator, \cite{askin2025general} propose an auditor that locates a candidate point of the curve on one sample, estimates its error rates on a second, and reports a violation if a confidence box around that point lies below the claimed curve. Sequential tests audit DP~\cite{gonzalez2025sequentially} and $f$-DP~\cite{kutta2026sequential} guarantees from streams of outputs with type I error control and adaptive sample sizes; our certificate is batch-based.

\section{Background on Differential Privacy, Trade-Off Functions and Auditing Techniques} \label{sec:background}

\subsection{Differential Privacy}

We denote the space of data points by $X$, a dataset of $n$ points by $D = (x_1,\ldots,x_n) \in X^n$, and the space of all datasets by $\mathcal{X}$. Datasets $D, D'$ are neighboring (written $D \simeq D'$) if one is obtained from the other by substituting a single element (the add/remove relation is treated analogously). Let $\mathcal{P}(\mathcal{O})$ denote the probability distributions on an output space $\mathcal{O}$.

\begin{defn} \label{def:dp}
Let $\veps \ge 0$ and $\delta \in [0,1]$. A mechanism $\mathcal{M} : \mathcal{X} \rightarrow \mathcal{P}(\mathcal{O})$ is $(\veps,\delta)$-DP if for every pair of neighboring datasets $D,D' \in \mathcal{X}$ and every measurable $E \subset \mathcal{O}$,
$$
\mathbb{P}( \mathcal{M}(D) \in E ) \leq \ee^\veps \, \mathbb{P} (\mathcal{M}(D') \in E ) + \delta.
$$
\end{defn}

Tight $(\veps,\delta)$-guarantees are stated most conveniently through the hockey-stick divergence (also called $\alpha$-divergence, see e.g.~\cite{balle2020privacy}), defined for parameter $\lambda \geq 0$ as 
\begin{equation} \label{eq:hsdiv}
	H_\lambda(P||Q) = \int \big[ p(t) - \lambda \, q(t) \big]_+ \, \dd t,
\end{equation}
where $[t]_+ = \max\{0,t\}$ and $p,q$ are the density or probability mass functions of $P,Q$, respectively. 
A mechanism $\M$ is $(\veps,\delta)$-DP if and only if $H_{\ee^\veps}(\M(D)||\M(D')) \leq \delta$ for all neighboring $D,D'$ (Theorem~1 of~\cite{balle2020privacy}), and we call
$$
\delta_{\mathcal{M}}(\veps) := \max_{D \simeq D'} H_{\ee^\veps}\big(\mathcal{M}(D)||\mathcal{M}(D')\big)
$$
the privacy profile of $\M$. 
For the Gaussian mechanism the privacy profile is analytic.

\begin{lem} \label{lem:gauss_dp}
Let $d_0,d_1 \in \mathbb{R}^d$, $\sigma \geq 0$, and let $P,Q$ be the densities of $\mathcal{N}(d_0,\sigma^2 I_d)$ and $\mathcal{N}(d_1,\sigma^2 I_d)$. Then for all $\veps \in \mathbb{R}$,
\begin{equation} \label{eq:delta_gaussian}
    H_{\ee^\veps}(P||Q) = \Phi\!\left( - \frac{\veps\sigma}{\Delta} + \frac{\Delta}{2\sigma} \right)
- \ee^\veps \, \Phi\!\left( - \frac{\veps\sigma}{\Delta} - \frac{\Delta}{2\sigma} \right),
\end{equation}
where $\Phi$ is the standard normal CDF and $\Delta = \norm{d_0 - d_1}_2$~\cite{balle2018gauss}.
\end{lem}

\subsection{Trade-Off Functions and $f$-DP} \label{sec:fdp}

DP also admits a hypothesis testing interpretation~\cite{wasserman2010statistical,dong2022gaussian}. In auditing this takes the form~\cite{nasr2023tight}
\begin{equation} \label{eq:hypotheses}
H_0: \ \theta \sim P \qquad \textrm{versus} \qquad H_1: \ \theta \sim Q,
\end{equation}
where $P$ and $Q$ arise by post-processing $\M(D)$ and $\M(D')$. For a rejection rule $0 \leq \phi \leq 1$ the type I error is $\alpha_\phi = \mathbb{E}_P[\phi]$ and the type II error is $\beta_\phi = 1 - \mathbb{E}_Q[\phi]$.

\begin{defn} \label{def:tradeoff}
The trade-off function of $P$ against $Q$ is
$$
T(P,Q)(\alpha) = \inf \{ \beta_{\phi} \, : \, \alpha_{\phi} \leq \alpha \}.
$$
A mechanism $\M$ is $f$-DP if $T(\M(D),\M(D')) \geq f$ for all neighboring $D,D'$.
\end{defn}
Proposition 1 of~\citep{dong2022gaussian} shows the following.
\begin{lem} \label{lem:tradeoff_char}
A function $f : [0,1] \to [0,1]$ is a trade-off function if and only if it is convex, continuous, non-increasing, and satisfies $f(x) \leq 1-x$.
\end{lem}

Notice that in Definition~\ref{def:tradeoff} the roles of $P$ and $Q$ are not symmetric. The following duality makes the connection between the trade-off function and hockey-stick divergence measure precise and is used repeatedly. The expression follows directly from Lemma~20 of~\cite{zhu2021optimal}, however we add the proof for completeness.

\begin{lem} \label{lem:conjugacy}
For any $P,Q$ on a common space and any $\veps \in \mathbb{R}$,
$$
\sup_{\alpha \in [0,1]} \big\{ 1 - \ee^{\veps} \alpha - T(P,Q)(\alpha) \big\} = H_{\ee^{\veps}}(Q||P).
$$
\begin{proof}
Let $f(\alpha) = T(P,Q)(\alpha).$
By Lemma~20 of~\cite{zhu2021optimal}, 
$$
H_{e^\varepsilon}(Q\|P) = 1 + f^*(-e^\varepsilon),
$$
where $f^*$ denotes the Fenchel conjugate of $f$~\cite{zhu2021optimal}. Using the definition of the convex conjugate,
$$
f^*(-e^\varepsilon)
=
\sup\nolimits_{\alpha\in[0,1]} \Bigl\{-e^\varepsilon \alpha - f(\alpha) \Bigr\}.
$$
Hence
\begin{equation*}
\begin{aligned}
    H_{e^\varepsilon}(Q\|P) &= 1+ \sup\nolimits_{\alpha\in[0,1]} \Bigl\{ -e^\varepsilon \alpha -T(P,Q)(\alpha)\Bigr\} \\
 &= \sup\nolimits_{\alpha\in[0,1]} \Bigl\{ 1 - e^\varepsilon \alpha -T(P,Q)(\alpha)\Bigr\},
\end{aligned}
\end{equation*}
which proves the identity.
\end{proof}
\end{lem}

The converse direction, reconstructing a trade-off function from point-wise profile values, is available via the relation 
$$
f(x) = \max_{\lambda \geq 0}\max\{0, 1 - h(\lambda) - \lambda x, \lambda^{-1}(1 - h(\lambda) - x)\}
$$
for a privacy profile $h \, : \, [0, \infty) \rightarrow [0, \infty)$~\cite{dong2022gaussian}. We use it only to compute exact reference curves in Section~\ref{sec:experiments}. The direction of the resulting bound is a known difficulty: by convexity, point-wise upper bounds on the profile give a lower bound on the trade-off function, whereas an auditor needs an upper bound, and obtaining one this way requires an optimistic profile approximation in the sense of~\cite{doroshenko2022connect}. This gap was left open in~\cite{koskela2025density}. The method of Section~\ref{sec:method} avoids this difficulty entirely.

Finally, a mechanism is $\mu$-GDP if its outputs on neighboring datasets are no more distinguishable than two unit-variance Gaussians $\mu$ apart~\cite{dong2022gaussian}.

\begin{defn} \label{def:gdp}
Let
$
G_\mu(\alpha) := \Phi\!\bigl(\Phi^{-1}(1-\alpha)-\mu\bigr),
$
the symmetric trade-off function $T(P,Q)$ determined by $P = N(0,1)$ and $Q = N(\mu,1)$.
$\mathcal{M}$ is $\mu$-GDP if $T(\M(D),\M(D'))(\alpha) \geq G_\mu(\alpha)$ for all $\alpha \in [0,1]$ and all neighboring $D,D'$.
\end{defn}

Given empirical upper bounds $\bar\alpha, \bar\beta$ for the errors of a single test, Definition~\ref{def:gdp} inverts to the standard empirical GDP estimate
\begin{equation} \label{eq:mu_low}
\mu_{\mathrm{emp}} = \Phi^{-1}(1-\bar{\alpha}) - \Phi^{-1}(\bar{\beta}),
\end{equation}
used in most experiments of~\cite{nasr2023tight}. Converting $\mu_{\mathrm{emp}}$ into $(\veps,\delta)$ bounds is valid only if the pair really is exactly $\mu$-GDP. Sections~\ref{sec:toy} and~\ref{sec:experiments} give examples where the conversion fails.

\subsection{Neyman--Pearson Tests and Level Sets} \label{sec:np}

The infimum in Definition~\ref{def:tradeoff} can be attained, and the optimal tests are characterized by the Neyman--Pearson lemma.

\begin{lem} \label{lem:np}
Let $P,Q$ have densities $p,q$ with respect to a common measure. For every $\alpha \in [0,1]$ there exist $\eta \geq 0$ and $\varrho \in [0,1]$ such that the test
$$
\phi_{\eta,\varrho}(t) = \begin{cases}
1, & q(t)/p(t) > \eta, \\
\varrho, & q(t)/p(t) = \eta, \\
0, & q(t)/p(t) < \eta,
\end{cases}
$$
has $\mathbb{E}_P[\phi_{\eta,\varrho}] = \alpha$, and any such test is optimal:
$T(P,Q)(\alpha) = 1 - \mathbb{E}_Q[\phi_{\eta,\varrho}]$.
\end{lem}

The optimal regions are therefore the level sets
\begin{equation} \label{eq:np_region}
R_\eta = \{ t : q(t)/p(t) > \eta \}, \qquad \eta \geq 0,
\end{equation}
and varying $\eta$ gives the whole trade-off function. Writing
\begin{equation} \label{eq:llr}
\ell(t) = \log q(t) - \log p(t),
\end{equation}
$R_\eta = \{ \ell > \log \eta \}$ is an upper level set of $\ell$ and the family $\{R_\eta\}$ is nested.

Hockey-stick divergences and Neyman--Pearson tests are different ways of describing the same object. The region giving $H_{\ee^\veps}(Q||P)$ is exactly $R_{\ee^\veps}$ and fixing $\veps$ determines one level set, and sweeping $\eta$ gives the $(\alpha,\beta)$-curve. In particular, for a partition $\mathcal{P} = \{I_1,\ldots,I_m\}$ with induced masses $p_j, q_j$, the binned divergence $\sum_j [ q_j - \ee^{\veps} p_j ]_+$ selects precisely the bins with $q_j/p_j > \ee^{\veps}$. Histogram-based profile estimation as in~\cite{koskela2025density} can thus already be seen as a level-set method, with the level sets restricted to unions of bins.

A threshold membership inference attack instead uses the half-lines
\begin{equation} \label{eq:thr_region}
R^{\mathrm{thr}}_\tau = \{ t : t > \tau \} \quad \textrm{or} \quad \{ t : t < \tau \},
\end{equation}
which coincide with level sets exactly under the following condition (see also Sec.~\ref{sec:mlr}).

\begin{defn} \label{def:mlr}
The pair $(P,Q)$ on $\mathbb{R}$ has a monotone likelihood ratio if $t \mapsto q(t)/p(t)$ is non-decreasing on its support.
\end{defn}

Under this condition, every $R_\eta$ is a half-line and threshold attacks are optimal. Without the condition, $R_\eta$ may be a union of disjoint intervals. Our central point is that the monotone likelihood ratio property belongs to the auditor's chosen score, not to the mechanism, so that not having it is a generic case rather than an exception.

\begin{example} \label{ex:relabel}
Consider an output $X\in\{1,2,3,4\}$ with $P(X=i)=1/4$ and
$Q(X=i)=(0.1,0.2,0.3,0.4)_i$. Its likelihood ratios $(0.4,0.8,1.2,1.6)$ are
increasing in the output value, so threshold tests are optimal. Under the
invertible relabeling $s(1)=2$, $s(2)=1$, $s(3)=4$, $s(4)=3$, the likelihood
ratios in score order become $(0.8,0.4,1.6,1.2)$. Both extreme ratios now lie in
the interior, and no half-line isolates them. At $\delta=0.01$ the pair satisfies
$\veps=0.875$ before and after the relabeling, but even with exact error rates
the best threshold test attains only $\veps=0.49$ after it. With $n=10^5$ samples
per distribution and confidence $95\%$, the certified threshold audit gives
$\veps$ lower bounds of $0.79$ before and $0.46$ after the relabeling, whereas our
method (Section~\ref{sec:main_method}) gives $0.80$ and $0.82$.
\end{example}

\subsection{Score-Based Auditing and Data Processing Inequality} \label{sec:scores_setup}

Let $X \sim \M(D)$, $X' \sim \M(D')$ be the raw outputs from the mechanism and let $s : \mathcal{O} \to \mathbb{R}$ be a measurable score function. The auditor observes i.i.d.\ samples from
\begin{equation} \label{eq:score_dists}
P \sim s \left( \M(D) \right), \qquad Q \sim s \left( \M(D') \right),
\end{equation}
In black-box auditing of ML training $s$ is typically a canary loss~\cite{jagielski2020auditing,nasr2021adversary,nasr2023tight,annamalai2024nearly}, in white-box auditing an inner product with a canary gradient~\cite{nasr2023tight,andrew2024one}, in LLM audits a canary log-probability ratio~\cite{mitchell2026advancing}.

Since $s$ is a post-processing function, the data processing inequality implies that $H_{\ee^{\veps}}(P||Q) \leq \delta_{\M}(\veps)$ for all $\veps \in \mathbb{R}$ which is equivalent to
\begin{equation} \label{eq:score_dpi}
T(P,Q) \geq T\big(\M(D),\M(D')\big),
\end{equation}
so any lower bound on the distinguishability of $P$ and $Q$ is valid for $\M$, and any upper bound on $T(P,Q)$ upper-bounds the mechanism's trade-off function.
\subsection{Confidence Bounds for Fixed Tests} \label{sec:ci}
Our trade-off function upper bounds rest on binomial confidence bounds for the two error rates of fixed rejection regions. If $R$ is a fixed region and $\wh \alpha = \tfrac{1}{n}\abs{\{ i : S_i \in R \}}$ is computed from $n$ i.i.d.\ samples $S_i \sim P$, then $n \wh \alpha \sim \mathrm{Bin}(n, P(R))$, and the one-sided Clopper--Pearson bound
\begin{equation} \label{eq:cp}
U(\wh \alpha; n, \gamma) = \sup \big\{ \pi \in [0,1] : \mathbb{P}_{Y \sim \mathrm{Bin}(n,\pi)}[ Y \leq n \wh \alpha ] \geq \gamma \big\}
\end{equation}
satisfies $\mathbb{P}[ P(R) \leq U(\wh \alpha; n, \gamma)] \geq 1 - \gamma$. The one-sided lower bound $L(\wh \alpha; n, \gamma)$ is defined symmetrically and satisfies $\mathbb{P}[ P(R) \geq L(\wh \alpha; n, \gamma)] \geq 1 - \gamma$. 

Notice that validity requires nothing of $R$ beyond it being fixed before the samples are drawn. The region may be chosen by any procedure as long as the choice is made on independent selection data. This is exactly the case with our sample splitting approach.

Second, adding more regions has a moderate effect on the CP bound width. Certifying $K$ regions in each test direction involves $4K$ one-sided bounds ($2K$ one-sided bounds for $T(P,Q)$ and $2K$ one-sided bounds for $T(Q,P)$), and applying~\eqref{eq:cp} at level $\gamma/(4K)$ to each gives simultaneous validity at level $1-\gamma$ by a union bound. Since $\gamma$ enters the width of~\eqref{eq:cp} only through $\log(4K/\gamma)$, certifying more regions costs a factor of order $\sqrt{\log K}$ in width.

\section{When Are Threshold Sweeps Optimal?} \label{sec:mlr}
Membership inference with thresholds recovers the whole trade-off curve exactly when the likelihood ratio is monotone. We show this rigorously for $P$ and $Q$ with continuous densities $p$ and $q$ on $\mathbb R$, $p>0$ everywhere. The result extends straightforwardly to distributions with finite support.

Write $L=q/p$.  Since $t\mapsto P\big((t,\infty)\big)$ decreases continuously and strictly from $1$ to $0$, for every $\alpha\in(0,1)$ there is a unique $t_\alpha$ with $P\big((t_\alpha,\infty)\big)=\alpha$. Let $H_\alpha=(t_\alpha,\infty)$ and define the right-threshold curve
$$
T_+(\alpha)=1-Q(H_\alpha),
$$
the type-II error of the right-threshold test. Since $\mathbf 1_{H_\alpha}$ is a test of size $\alpha$, always $T(P,Q)\le T_+$; the sweep is {fully optimal} if $T(P,Q)=T_+$ on $[0,1]$. The left-threshold curve $T_-$ is defined with $(-\infty,t_\alpha)$ in place of $(t_\alpha,\infty)$.

\begin{prop} \label{prop:threshold_mlr}
The right-threshold sweep is fully optimal if and only if $L$ is non-decreasing, and the left-threshold sweep is fully optimal if and only if $L$ is non-increasing. Consequently, a threshold sweep recovers $T(P,Q)$ exactly if and only if the score pair has a monotone likelihood ratio.
\end{prop}

\begin{proof}

Let $L$ be non-decreasing, fix $\alpha\in(0,1)$ and put $c=L(t_\alpha)$, so that $L\ge c$ on $H_\alpha$ and $L\le c$ off $H_\alpha$. For any test $0\le\phi\le1$ with $\mathbb E_P\phi\le\alpha$, using $q=Lp$,
\[
Q(H_\alpha)-\mathbb E_Q\phi
=\int(\mathbf 1_{H_\alpha}-\phi)(L-c)\,p\;+\;c\,(\alpha-\mathbb E_P\phi)\;\ge\;0,
\]
because both factors of the integrand are $\ge0$ on $H_\alpha$ and $\le0$ off it. Hence no test of size at most $\alpha$ has smaller type-II error than $H_\alpha$, i.e.\ $T_+(\alpha)=T(P,Q)(\alpha)$.

We next prove the other direction, i.e., assume the test is optimal. Differentiating $P\big((t_\alpha,\infty)\big)=\alpha$ gives $\mathrm dt_\alpha/\mathrm d\alpha=-1/p(t_\alpha)$, and therefore
\[
T_+'(\alpha)=\frac{\mathrm d}{\mathrm d\alpha}\Big(1-\int_{t_\alpha}^\infty q\Big)=q(t_\alpha)\,\frac{\mathrm dt_\alpha}{\mathrm d\alpha}=-L(t_\alpha).
\]
If the sweep is fully optimal then $T_+=T(P,Q)$ is convex (Lemma~\ref{lem:tradeoff_char}), so $T_+'$ is non-decreasing, i.e.\ $\alpha\mapsto L(t_\alpha)$ is non-increasing. Since $\alpha\mapsto t_\alpha$ is strictly decreasing and ranges over all of $\mathbb R$, $L$ is non-decreasing. Proving for left thresholds goes analogously.
\end{proof}

\section{Supporting Identities and Toy Calculations} \label{sec:toy_proofs}

\subsection{Proof of Lemma~\ref{lem:needle_truth}}

\begin{proof}
The likelihood ratio~\eqref{eq:needle_lr} takes the values $30.7$ on $I$
and $0.7$ off $I$. Hence the Neyman--Pearson rejection regions are
$\emptyset\subset I\subset(0,1)$ and randomization between consecutive regions
gives the trade-off curve, which passes through
$$
(P(I),1-Q(I))=(0.01,0.693)
$$
and gives the formula for $T(P,Q)$.

For the two profile directions, direct maximization over the two
likelihood-ratio levels gives
$$
\begin{aligned}
H_{\ee^\veps}(Q\Vert P) &= [0.307-0.01\ee^\veps]_+ +[0.693-0.99\ee^\veps]_+,\\
H_{\ee^\veps}(P\Vert Q)
 &= [0.99-0.693\ee^\veps]_+ + [0.01-0.307\ee^\veps]_+.
\end{aligned}
$$
For $\veps\geq0$, the second term in both expressions vanishes. Taking the maximum of the remaining terms shows the claim.
\end{proof}

\subsection{Proof of Lemma~\ref{lem:needle_thr}}
\begin{proof}
For any half-line $R$, let $r=P(R)$ and $h=|R\cap I|$, where $I$ is the support of the spike. Straightforward calculation shows that whenever $r>0$,
$$
\frac{Q(R)}{P(R)}=0.7+30\,\frac{h}{r},
\qquad
\frac{P(R)}{Q(R)}
=\left(0.7+30\,\frac{h}{r}\right)^{-1}.
$$
The second ratio is at most $1/0.7$, with equality exactly when $h=0$. For the first, note that any half-line meeting $I=[0.495,0.505]$ has $P$-mass at least $0.495$ while $h\le0.01$, so
$$
\frac{Q(R)}{P(R)}\le 0.7+30\cdot\frac{0.01}{0.495}<1.312<\frac{1}{0.7}.
$$
Hence $\max\{Q(R)/P(R),\,P(R)/Q(R)\}\le 1/0.7$ for every half-line, with equality for every half-line of positive mass disjoint from $I$.
\end{proof}

\begin{lem}
The smallest $\mu$ such that both $T(P,Q)\geq G_\mu$ and
$T(Q,P)\geq G_\mu$ for the toy pair is
$$
\mu_\star=\Phi^{-1}(0.99)-\Phi^{-1}(0.693)=1.8220.
$$
\end{lem}

\begin{proof}
This follows from the fact that $T(P,Q)$ is the piecewise-linear curve through
$(0,1)$, $(0.01,0.693)$, $(1,0)$. Using $\alpha=0.01$ and $\beta=0.693$ and the expression~\eqref{eq:mu_low} to determine $\mu$-parameter via $\alpha$ and $\beta$, and the fact that GDP trade-off function is symmetric, the claim follows.
\end{proof}

\section{Adaptive Neyman--Pearson Auditing} \label{sec:method}

We give here more details on the method described in Section~\ref{sec:main_method}. First, we fix 
a neighboring dataset pair and a scalar score, and let $P,Q$ be the induced score
distributions. The auditor observes
$$
\mathcal S_P=\{S_1,\ldots,S_N\}\stackrel{\mathrm{iid}}{\sim}P,\qquad
\mathcal S_Q=\{S'_1,\ldots,S'_N\}\stackrel{\mathrm{iid}}{\sim}Q.
$$
Then, we split each sample into independent selection and evaluation parts,
$\mathcal D_1$ and $\mathcal D_2$, of sizes $n_1$ and $n_2$. Splitting
the data into a part used for choosing a hypothesis and a part used for
testing is the same device that makes  classifier two-sample
tests valid~\cite{lopez2017revisiting,kim2021classification}. In the
DP-auditing literature it appears in StatDP~\cite{ding2018detecting}  and in
DP-Sniper~\cite{bichsel2021dpsniper}.

Using only $\mathcal D_1$, we construct measurable regions $\widehat R_1,\ldots,\widehat R_K$ for distinguishing $Q$ from $P$, and regions $\widehat R'_1,\ldots,\widehat R'_K$ for the reverse direction. The
construction may be arbitrary. On $\mathcal D_2$, we measure the counts
$$
X_k=\#\{S\sim P:S\in\widehat R_k\},\qquad
Y_k=\#\{S'\sim Q:S'\in\widehat R_k\}.
$$
Let $U_{\rm CP}(x;n,\eta)$ and $L_{\rm CP}(x;n,\eta)$ denote the exact
one-sided Clopper--Pearson upper and lower bounds at error probability
$\eta$. Equivalently,
$$
\begin{aligned}
U_{\rm CP}(x;n,\eta)
 &=\operatorname{Beta}^{-1}(1-\eta;x+1,n-x),\\
L_{\rm CP}(x;n,\eta)
 &=\operatorname{Beta}^{-1}(\eta;x,n-x+1),
\end{aligned}
$$
with $U_{\rm CP}(n;n,\eta)=1$ and $L_{\rm CP}(0;n,\eta)=0$.
Set, for $\eta=\gamma/(4K)$,
$$
U_{\alpha,k}=U_{\rm CP}(X_k;n_2,\eta),\qquad
L_{q,k}=L_{\rm CP}(Y_k;n_2,\eta).
$$
The primed quantities $U'_{\alpha,k}$ and $L'_{p,k}$ are defined analogously with $P,Q$ exchanged.

\begin{thm}
\label{thm:validity}
With probability at least $1-\gamma$, for all $k\in[K]$,
\begin{equation} \label{eq:thm16}
\begin{aligned}
P(\widehat R_k)&\leq U_{\alpha,k},
&Q(\widehat R_k)&\geq L_{q,k},\\
Q(\widehat R'_k)&\leq U'_{\alpha,k},
&P(\widehat R'_k)&\geq L'_{p,k}
\end{aligned}.
\end{equation}
Consequently,
$$
T(P,Q)(U_{\alpha,k})\leq1-L_{q,k},\qquad
T(Q,P)(U'_{\alpha,k})\leq1-L'_{p,k}
$$
simultaneously for all $k$.
\end{thm}

\begin{proof}
All selected regions are fixed and
independent of $\mathcal D_2$. Each evaluation count is therefore binomial
with the corresponding region probability. Exact one-sided coverage and a
union bound over $4K$ bounds gives inequalities~\eqref{eq:thm16} with
probability at least $1-\gamma$, hence also unconditionally.

On this event, the test $\mathbf1_{\widehat R_k}$ has type-I error at most
$U_{\alpha,k}$ and type-II error at most $1-L_{q,k}$, proving the first trade-off
inequality. The reverse inequality is identical.
\end{proof}

We next show how to convert certified error rates of a family of regions to a certified
trade-off function and a certified privacy profile.

\begin{thm} \label{thm:convex}
On the event of Theorem~\ref{thm:validity}, let $\widehat U$ be the greatest
convex, non-increasing function lying below
$$
(0,1),\quad(1,0),\quad
\{(U_{\alpha,k},1-L_{q,k}):k\in[K]\}.
$$
Then, with probability at least $1-\gamma$,
$$
T(P,Q)(\alpha)\leq\widehat U(\alpha)
\qquad\text{for every }\alpha\in[0,1].
$$
The same construction from the primed points upper-bounds $T(Q,P)$.
\end{thm}

\begin{proof}
By Theorem~\ref{thm:validity}, with probability at least \(1-\gamma\),
the trade-off function \(T(P,Q)\) lies below every certified point
\[
(0,1),\quad (1,0),\quad
\{(U_{\alpha,k},1-L_{q,k}) : k\in[K]\}.
\]
Moreover, \(T(P,Q)\) is convex and non-increasing and satisfies
\(T(P,Q)(0)=1\) and \(T(P,Q)(1)=0\).

On this event, \(T(P,Q)\) is therefore a convex, non-increasing function
with endpoints \((0,1)\) and \((1,0)\) that lies below every certified
point. Since \(\widehat U\) is defined as the greatest function with
these properties, it follows that with probability at least $1-\gamma$,
\[
T(P,Q)(\alpha)\le \widehat U(\alpha)
\qquad\text{for all }\alpha\in[0,1].
\]
The argument for \(T(Q,P)\) is identical.
\end{proof}

Because the certified points lie above the true curve, the
hull of the certified points is a valid upper bound.

\begin{cor} \label{cor:profile}
On the same event, for every $\veps\geq0$,
$$
\begin{aligned}
\widehat\delta_{Q\Vert P}(\veps)
 &=\max_{k\in[K]}[L_{q,k}-\ee^\veps U_{\alpha,k}]_+
 \leq H_{\ee^\veps}(Q\Vert P),\\
\widehat\delta_{P\Vert Q}(\veps)
 &=\max_{k\in[K]}[L'_{p,k}-\ee^\veps U'_{\alpha,k}]_+
 \leq H_{\ee^\veps}(P\Vert Q).
\end{aligned}
$$
Their maximum is a lower confidence bound on the score privacy profile. At a
target $\delta$, a corresponding lower bound is
$$
\widehat\veps(\delta)
=\max\left\{
\max_k\log\frac{L_{q,k}-\delta}{U_{\alpha,k}},
\max_k\log\frac{L'_{p,k}-\delta}{U'_{\alpha,k}},
0\right\},
$$
where terms with non-positive numerator are omitted.
\end{cor}

\begin{proof}
For each selected region,
$$
H_{\ee^\veps}(Q\Vert P)
\geq Q(\widehat R_k)-\ee^\veps P(\widehat R_k)
\geq L_{q,k}-\ee^\veps U_{\alpha,k}.
$$
Take positive parts and maximize over $k$. The reverse direction is
identical. Solving the same inequalities for $\veps$ gives the expression for $\widehat\veps(\delta)$.
\end{proof}

\subsection{Selecting adaptive regions} \label{sec:selection}

The estimation and auditing stage does not constrain the selection stage. Tightness suggests estimating
the log-likelihood ratio
$\ell(s)=\log q(s)-\log p(s)$ on $\mathcal D_1$ and using its nested upper
level sets, which by Lemma~\ref{lem:np} are the optimal regions. Any
density-ratio estimator or plug-in level-set
estimator may be
used. Two approaches that we suggest are:

\begin{enumerate}
\item (Data-adaptive histograms) Construct any data-dependent interval
partition from the pooled selection scores (i.e., those of both $P$ and $Q$), 
for example by recursive splitting followed by merging adjacent cells with too few observations. With selection
counts $x_j,y_j$, assign cell $j$ the smoothed score
$$
\widehat\ell_j
=\log\frac{y_j+1}{x_j+1},
$$
order cells by decreasing $\widehat\ell_j$, and set the levels $t_k$ in a corresponding order.
The resulting regions are unions of intervals and can therefore recover
non-monotone likelihood-ratio level sets. This is the histogram method
of~\cite{koskela2025density} with two changes: the bins are placed at
data-dependent quantiles rather than equidistantly, and the histogram is used
only to order candidate regions.

\item (Classifier score) Pool the selection samples (i.e., those of both $P$ and $Q$) with balanced labels,
fit any classifier $\widehat\eta(s)$, and use
$\widehat\ell(s)=\operatorname{logit}\widehat\eta(s)$. This is the selection
rule of DP-Sniper~\cite{bichsel2021dpsniper}, which thresholds the estimated
posterior $\widehat\eta$ at a level chosen so that the region has a
prescribed mass under one of the two distributions. The ordering by
$\operatorname{logit}\widehat\eta$ coincides with the ordering by
$\widehat\eta$. It also extends directly to vector-valued mechanism outputs/representations, as in~\cite{bichsel2021dpsniper} and in classifier two-sample
tests~\cite{lopez2017revisiting,kim2021classification}.
\end{enumerate}

The complete audit is therefore: split the samples, select $K$ regions in each direction using only $\mathcal D_1$, compute the $4K$ one-sided binomial bounds on $\mathcal D_2$ at level $\gamma/(4K)$, convexify the certified points in each direction  and report the trade-off function and $\veps$ bounds
via Corollary~\ref{cor:profile}.

\section{Experimental Results} \label{sec:experiments}

\para{Audit configuration.} \label{sec:exp_config}
Unless stated otherwise, the $N$ scores per distribution are split into three equal parts. The first part gives $M = 3000$ pooled-quantile bins, the second the ordering of the bins by $\log\frac{y_j+1}{x_j+1}$ and the nested regions with target masses $\{2^{-k/2}\}\cup\{1-2^{-k/2}\}$, and the third the Clopper--Pearson bounds at overall confidence $1-\gamma = 0.95$. $\veps$ lower bounds follow from Corollary~\ref{cor:profile}, simultaneously for all $\delta$.

\para{Baselines.}
\emph{Threshold bound}: half-line regions at pooled quantiles of the selection sample, in both tails, bounded in the same way. It is a valid high-confidence bound, restricted to thresholds. \emph{$\mu$-GDP estimate}~\eqref{eq:mu_low} of~\cite{nasr2023tight}, with the threshold chosen on all scores. It has no confidence guarantee.

\subsection{Toy Examples} \label{sec:exp_toy}

\subsubsection{Narrow spike: experimental details for Table~\ref{tab:toy}} \label{app:toy_details}

Table~\ref{tab:toy} (Section~\ref{sec:experiments_main}) collects the $\veps$ lower bounds for the pair of Definition~\ref{def:needle} at $n = 10^5$; the failures of the baselines are those of Section~\ref{sec:toy}. Of the three methods with a confidence guarantee, only ours is close to the truth.

\para{Baselines.}
The threshold entry is the population optimum of
Lemma~\ref{lem:needle_thr} (simulation gives $0.33$). The $\mu$-GDP
entry uses the oracle region $I$ with exact error rates, giving
$\mu_{\mathrm{emp}}=1.8220$, which is converted to an $\veps$-value via~\eqref{eq:delta_gaussian}.
The KDE entry uses~\eqref{eq:kde_attenuation} with bandwidth $b=0.02$. Fixed-bin
histograms use $k$ equally spaced bins and the high-confidence profile bound
\eqref{eq:tv_certified} with
$\tau=\max\{\sqrt{k/n},\sqrt{2\log(2/\gamma)/n}\}$ in both divergence
directions~\cite{koskela2025density}, giving
$1.442\pm0.012$ ($k=15$) and $1.886\pm0.009$ ($k=100$).

\para{Our method.}
We split the samples equally ($n_1=n_2=5\times10^4$). Candidate bins are
formed from pooled-sample quantiles, using geometric spacing in the tails
and $200$ uniformly spaced bulk levels. Bins are ranked by the smoothed
log-likelihood ratio $\log\frac{N^Q_j+1}{N^P_j+1}$,
and candidate regions are taken such that their estimated $P$-mass is
close to the grid $\{2^{-k/2}\}\cup\{1-2^{-k/2}\}$, $k \in [K]$. Repeating the procedure with
$P$ and $Q$ exchanged gives about $56$ candidate regions in total.

\subsubsection{Equal means, different variances} \label{sec:exp_vargauss}

\begin{figure}[h!]
\centering
\begin{minipage}[t]{0.48\textwidth}
\centering
\includegraphics[width=\linewidth]{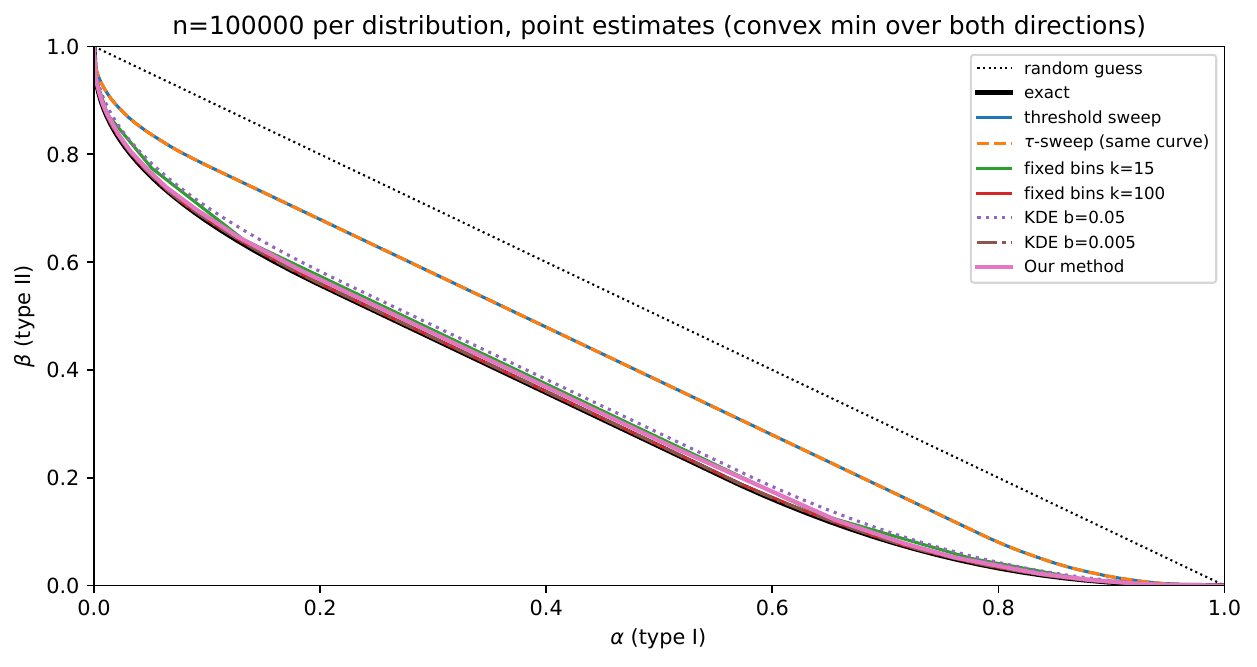}
\caption{Point estimates of the symmetric trade-off function for the pair~\eqref{eq:vargauss} at
$n=10^5$, comparing thresholding, fixed-bin baselines, and our method.}
\label{fig:exp_vargauss_point}
\end{minipage}\hfill
\begin{minipage}[t]{0.48\textwidth}
\centering
\includegraphics[width=\linewidth]{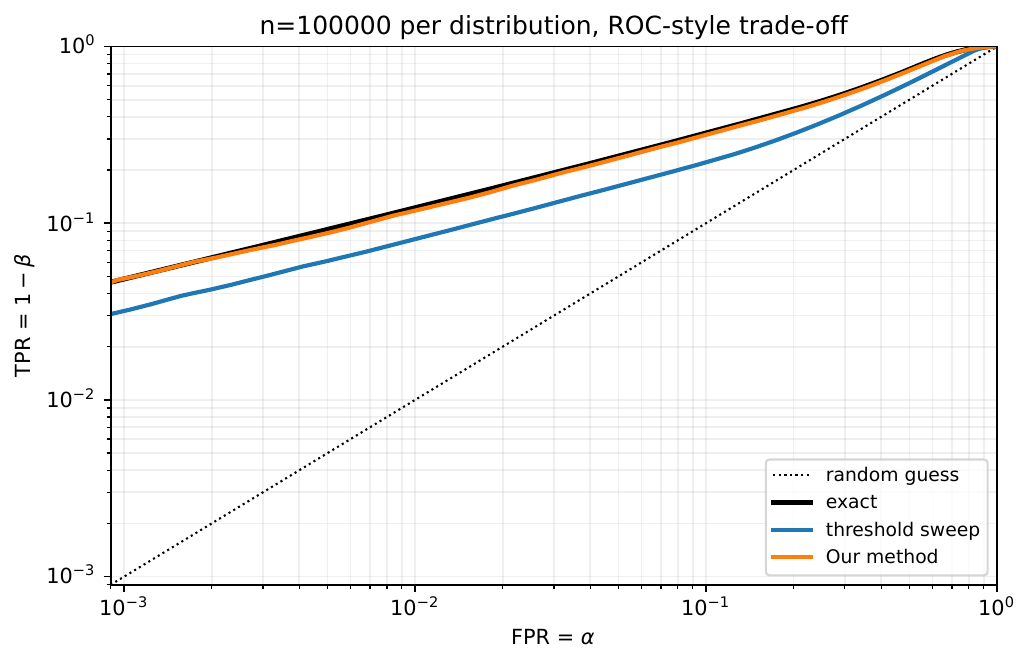}
\caption{TPR vs.\ FPR for thresholding and our method on the pair~\eqref{eq:vargauss}, $n = 10^5$.
Log scales, starting at FPR $= 9\times 10^{-4}$.}
\label{fig:exp_vargauss_roc}
\end{minipage}
\end{figure}

The pair~\eqref{eq:vargauss} of Section~\ref{sec:experiments_main} has the log-likelihood ratio
$\ell(s) = \log \frac{\sigma_P}{\sigma_Q} - \frac{\kappa}{2} (s-\mu)^2$ with $\kappa = \sigma_Q^{-2} - \sigma_P^{-2} > 0$, an inverted parabola. The Neyman--Pearson regions of~\eqref{eq:np_region} are the central intervals
$\{\lvert s-\mu\rvert < c\}$ for $T(P,Q)$ and the two-sided tails $\{\lvert s-\mu\rvert > c\}$ for $T(Q,P)$, so no half-line is optimal in either direction (Proposition~\ref{prop:threshold_mlr}), and
$$
T(P,Q)(\alpha) = 2\,\Phi\!\left(-\tfrac{\sigma_P}{\sigma_Q}\Phi^{-1}\!\big(\tfrac{1+\alpha}{2}\big)\right),\qquad
T(Q,P)(\alpha) = 2\,\Phi\!\left(\tfrac{\sigma_Q}{\sigma_P}\Phi^{-1}\!\big(1-\tfrac{\alpha}{2}\big)\right)-1.
$$
We draw $n = 10^4$ samples from each of $P$ and $Q$ and run all methods at $\gamma = 0.05$. The high-confidence ($99\%$, i.e., $\gamma = 0.01$) upper bounds are shown in Figure~\ref{fig:exp_vargauss_certified} (Section~\ref{sec:experiments_main}), and Table~\ref{tab:vargauss} summarizes the $\veps$ lower bound, the AUC and the TPR at small FPR. Figures~\ref{fig:exp_vargauss_point} and~\ref{fig:exp_vargauss_roc} show, at $n = 10^5$, the point estimates without confidence statement and the TPR-vs-FPR comparison between thresholding and our method.

\begin{table}[h!]
\centering
\caption{Same-mean Gaussian pair~\eqref{eq:vargauss}: audit summary ($n = 10^4$, $\gamma = 0.05$, $\hat\varepsilon$ at $\delta = 10^{-3}$). AUC and TPR are computed from point estimates without confidence statement, so they can exceed the exact values.}
\label{tab:vargauss}
\small
\begin{tabular}{lcccc}
\toprule
Method & $\hat\varepsilon$ ($\delta = 10^{-3}$) & AUC & TPR@FPR=$10^{-3}$ & TPR@FPR=$10^{-2}$ \\
\midrule
Exact & 8.334 & 0.698 & 0.048 & 0.122 \\
Threshold sweep & 3.068 & 0.610 & 0.032 & 0.081 \\
Our method & 3.945 & 0.691 & 0.049 & 0.118 \\
\bottomrule
\end{tabular}
\end{table}

\subsection{Black-Box Auditing of DP-SGD} \label{sec:experiments_blackbox}

We use the black-box framework of~\cite{nasr2023tight}: the score is the loss of an auditing sample $z' = (x', y')$ on the final model, trained on $D$ ($Q$) or on $D' = D \cup \{z'\}$ ($P$), with $n = 10^4$ training runs each.

\para{Setup.} $D$ consists of $N = 1000$ MNIST~\cite{Lecun} training images of the digits $0$ and $1$, with pixels in $[0,1]$. The model is a linear classifier with two outputs and no bias, initialized at zero and trained with cross-entropy loss and DP-SGD~\cite{Abadi2016} (Opacus~\cite{yousefpour2021opacus}) without momentum, using full batches for $T = 9$ steps with clipping norm $C = 1$ and noise multiplier $\sigma = \sqrt{T}/\mu$. Both $D$ and $D'$ are normalized by the same batch size $N$. Each step is then a Gaussian mechanism with sensitivity $C$ and noise scale $\sigma C$, and the training run is exactly $\mu$-GDP; we claim $\mu = 1.75$ ($\sigma \approx 1.71$). The input $x'$ is supported on the pixels that are zero in all images of $D$, with $\|x'\| = 100$, so that the canary's gradient is clipped in every step. The learning rate ($\approx 0.69$) is chosen such that the canary's output does not saturate. The label $y'$ is drawn uniformly from $\{0,1\}$ in each run, and the score is the cross-entropy loss of $x'$ with respect to class $0$.

\begin{figure}[h!]
\centering
\begin{minipage}[t]{0.48\textwidth}
\centering
\includegraphics[width=\linewidth]{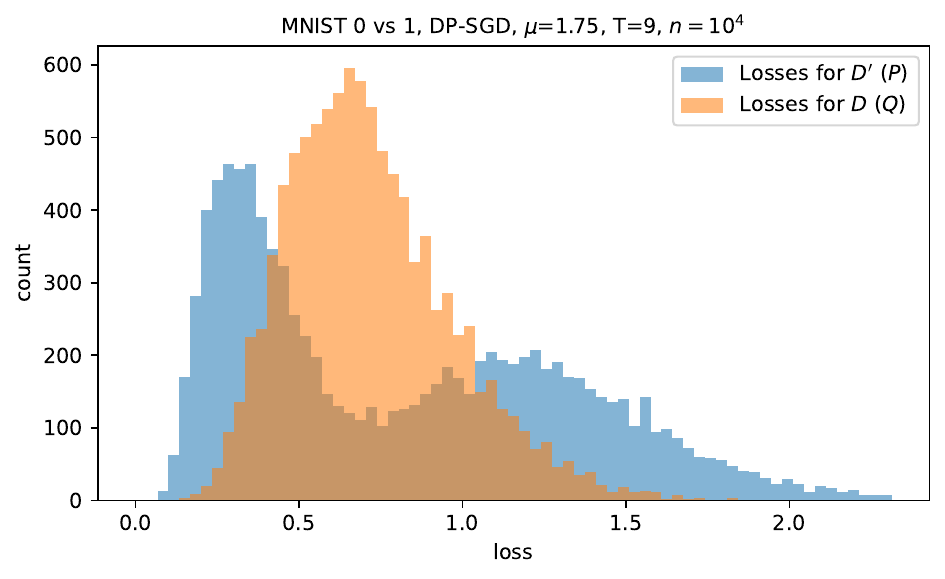}
\caption{Black-box auditing of DP-SGD on MNIST ($\mu = 1.75$, $T = 9$, $n = 10^4$): histograms of the loss $\ell(\theta, x')$ with respect to class $0$ at the end of training, for models trained on $D$ ($Q$) and on $D' = D \cup \{z'\}$ ($P$) with a random canary label. Under $P$ the loss is bimodal, with modes on both sides of $Q$, so the likelihood ratio is not monotone.}
\label{fig:e4}
\end{minipage}\hfill
\begin{minipage}[t]{0.48\textwidth}
\centering
\includegraphics[width=\linewidth]{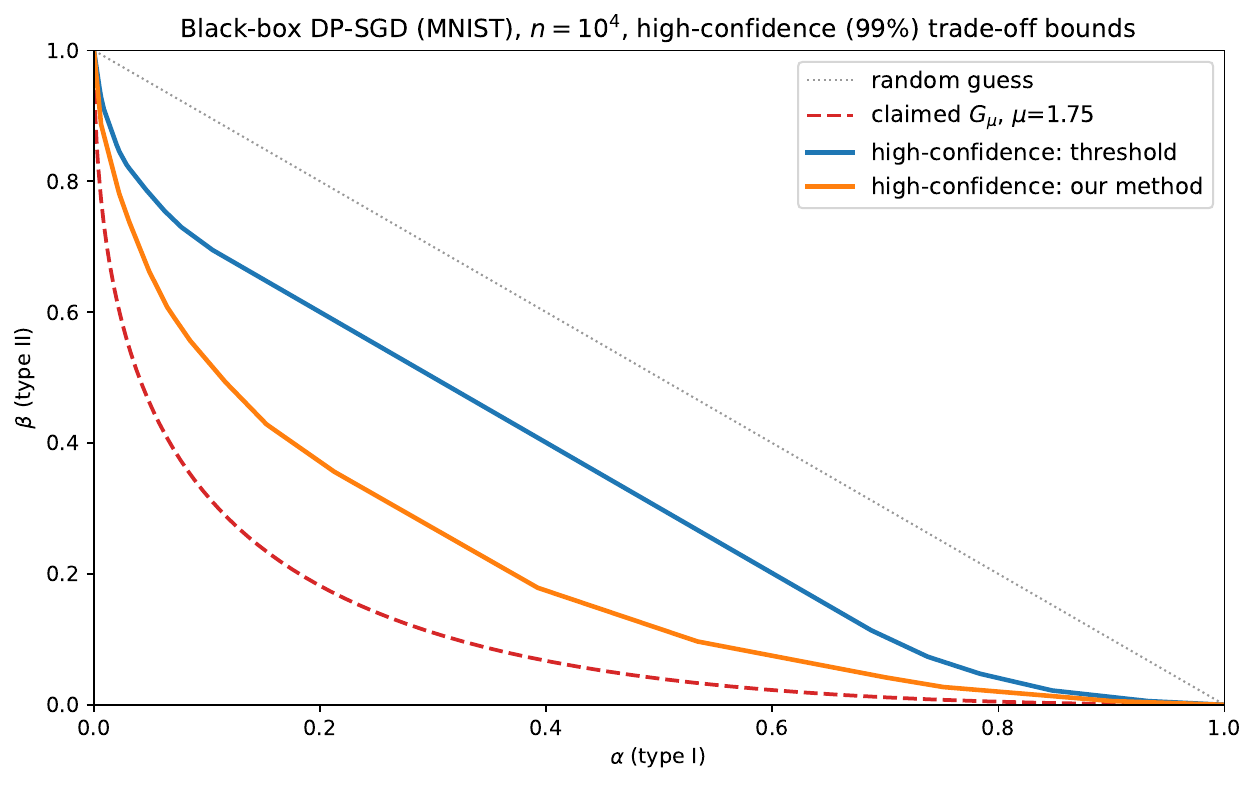}
\caption{Black-box auditing of DP-SGD on MNIST: high-confidence ($99\%$) upper bounds on the symmetric trade-off function $\mathrm{conv}(\min(T(P,Q), T(Q,P)))$ of the loss scores, threshold bound and our bound, together with the claimed curve $G_\mu$, $\mu = 1.75$.}
\label{fig:e6}
\end{minipage}
\end{figure}

\para{A two-sided score.} The canary's pixel weights receive only DP noise and the canary's own gradient, so the canary shifts its logit margin by $\pm\mu$ noise standard deviations, with the sign set by $y'$. The audit remains valid with a random sign: against the mixture $P$, the type~II error of any test is the average of two errors above the claimed curve. Under $P$ the loss is bimodal, with modes on both sides of $Q$ (Figure~\ref{fig:e4}), so the likelihood ratio is not monotone and a threshold can use only one mode. Scoring the loss with respect to $y'$ would make the likelihood ratio monotone again. We keep the label-agnostic score to model an auditor who fixes the score in advance, or who does not know the label, e.g., when the canary is inserted by another party; our method needs no redesign of the score.

\para{Results.} Figure~\ref{fig:e6} shows the two high-confidence ($99\%$) upper bounds on the symmetric trade-off function. Our bound is substantially tighter than the threshold bound over the whole range of $\alpha$. Neither bound crosses the claimed curve, as expected for a correct implementation. The remaining gap to $G_\mu$ is largely inherent to the score: in the idealized model above, the exact trade-off function of the score pair lies up to $0.14$ above $G_{1.75}$, because the random sign halves the mass available on each side.

\end{document}